\documentclass[10pt,twocolumn,letterpaper]{article}

\usepackage[pagenumbers]{cvpr}
\usepackage[T1]{fontenc}
\usepackage{booktabs}
\usepackage{multirow}
\usepackage{makecell}
\usepackage{graphicx}

\definecolor{cvprblue}{rgb}{0.21,0.49,0.74}
\usepackage[pagebackref,breaklinks,colorlinks,allcolors=cvprblue]{hyperref}

\def\confName{CVPR}
\def\confYear{2027}

\title{HeteroMix: A Metadata-Conditioned Mixture-of-Experts Foundation Model for Heterogeneous Earth Observation}

\author{
	Jin Sun$^{1,2,3,*}$, Xue Wang$^{1,3,4,*}$, Chao Niu$^{1,3,4}$, Renjie Ji$^{1,3,4}$,\\
	Xikang Yue$^{1,2,3}$, Jingyi Feng$^{1,2,3}$, Yuqing Pan$^{2}$, Kun Tan$^{1,2,3,\dagger}$\\
	{\small $^{1}$Key Laboratory of Spatial-Temporal Big Data Analysis and Application of Natural Resources in Megacities}\\
	{\small (Ministry of Natural Resources), East China Normal University, Shanghai, 200241, China}\\
	{\small $^{2}$School of Geospatial Artificial Intelligence, East China Normal University, Shanghai, 200241, China}\\
	{\small $^{3}$Key Laboratory of Geographic Information Science, East China Normal
	University, Shanghai, 200241, China}\\
	{\small $^{4}$School of Geographic Sciences, East China Normal University, Shanghai, 200241, China}\\
}

\begin{document}
\maketitle
\begin{abstract}
Earth observation (EO) data span multiple modalities and exhibit substantial heterogeneity in spatial resolution, spectral characteristics, and temporal coverage, making it challenging for existing foundation models to capture both shared cross-modal patterns and modality-specific characteristics. To address this challenge, this work introduces HeteroST-100M, a large-scale spatiotemporal pretraining dataset comprising approximately 100 million image patches. It integrates spatially aligned observations from eight distinct EO data sources across seven spatial resolution levels, ranging from 0.5 to 30 m, with diverse temporal sampling patterns and product types. Building on this dataset, HeteroMix is proposed as a metadata-conditioned mixture-of-experts framework that leverages physical observation descriptors to dynamically adapt tokenization and expert routing within a shared encoder. This design facilitates cross-modal knowledge sharing while preserving modality-specific characteristics. We pretrain HeteroMix with multimodal masked reconstruction, enabling its unified Transformer encoder to learn sensor-agnostic representations that generalize to both seen and unseen sensor configurations. Experiments on PANGAEA show that HeteroMix outperforms larger state-of-the-art models while requiring substantially fewer computational resources. The dataset, pre-trained model weights, and code are available at \url{https://github.com/jinsun1999/HeteroMix}.
\end{abstract}

\begin{figure}[!t]
	\centering
	\includegraphics[width=\columnwidth]{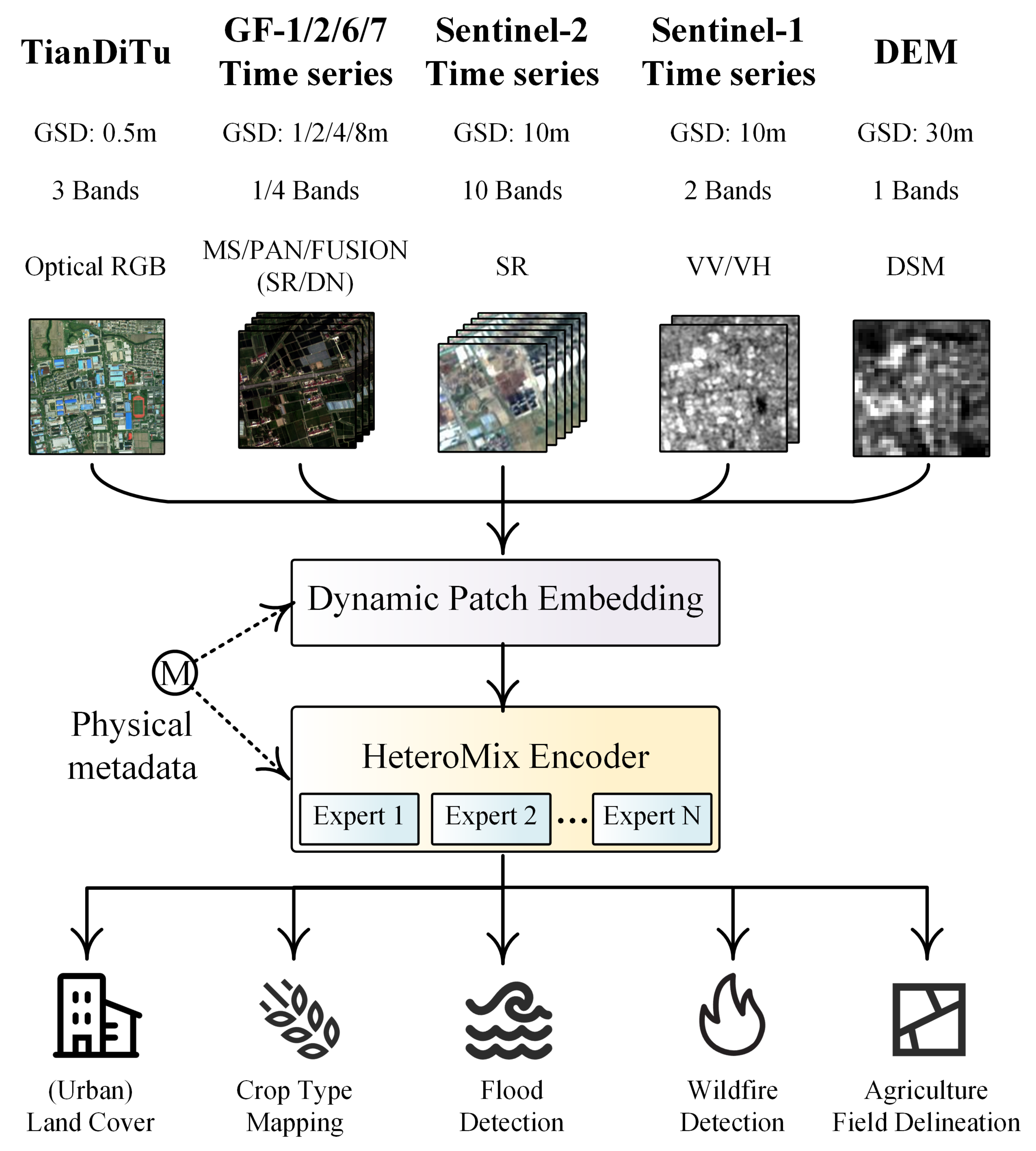}
	\caption{\textbf{Visual workflow of HeteroMix.} HeteroMix uses physical observation metadata to condition dynamic patch embedding, mapping heterogeneous EO observations into a shared representation space. Its metadata-conditioned mixture-of-experts encoder performs adaptive token-level routing, enabling modality-adaptive processing and cross-modal feature sharing. The learned representations achieve strong performance across a diverse range of downstream EO tasks.}
	\label{fig:fig1}
\end{figure}

\begin{figure*}[t]
	\centering
	\includegraphics[width=\textwidth]{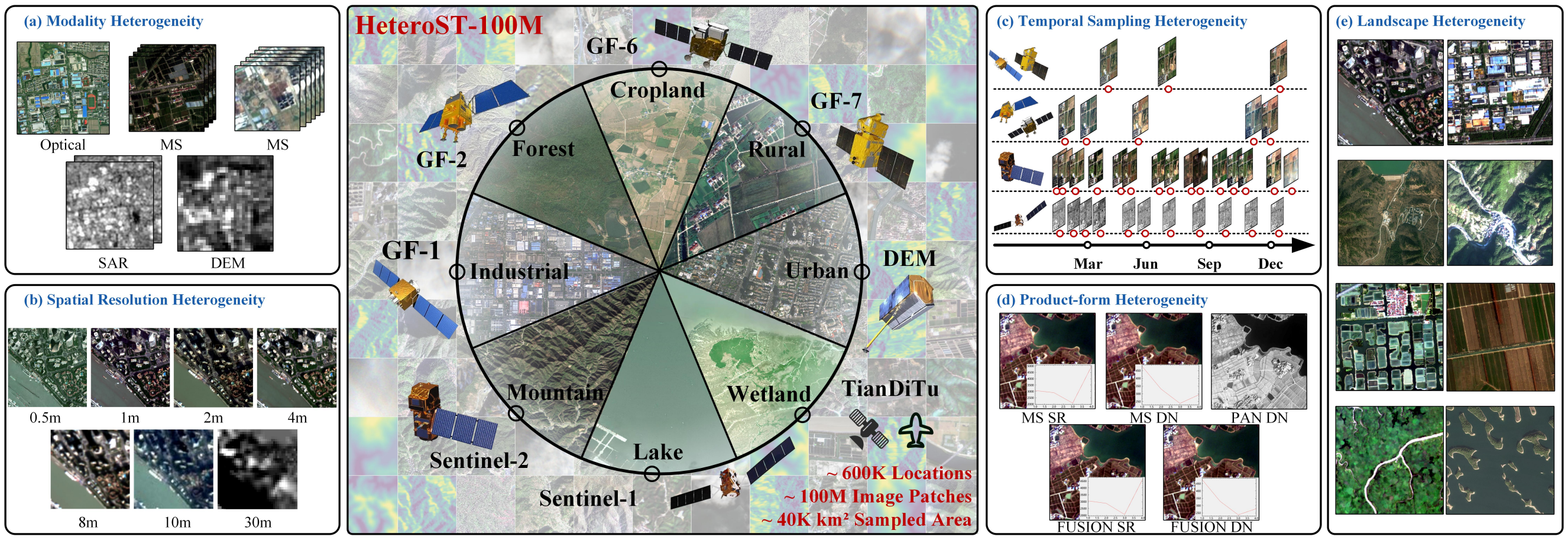}
	\caption{\textbf{Overview of HeteroST-100M.} The dataset comprises approximately 100 million image patches from eight EO data sources across 600,000 locations, covering an area of 40,000 km². The central panel illustrates the diversity of data sources and landscapes, while the surrounding panels highlight five dimensions of heterogeneity: (a) sensing modalities, (b) spatial resolutions, (c) temporal sampling patterns, (d) product types, and (e) landscape characteristics.}
	\label{fig:fig3}
\end{figure*}

\section{Introduction}
\label{sec:intro}

Earth observation (EO) data provide a rich source of information for understanding the Earth's surface and monitoring environmental dynamics~\cite{Xiao25}. With the increasing availability of satellite, airborne, and other remote sensing platforms, EO observations have become increasingly diverse in terms of sensing modalities, spatial resolutions, spectral characteristics, temporal coverage, and data products. Such heterogeneity offers complementary perspectives of the Earth's surface, enabling more comprehensive characterization of complex geographic phenomena and supporting a wide range of applications, including land cover mapping~\cite{Garnot21,Toker22}, agricultural monitoring~\cite{Zhu25,Garnot21}, and urban analysis~\cite{Li23}. Early multimodal EO foundation models typically address this heterogeneity by incorporating sensor-specific encoders to process different types of observations~\cite{Fuller23,Guo24,Astruc24,Labatie26,Cong22}. However, extending these models to new sensors or modalities often requires additional architectural components and model retraining, limiting their scalability and generalization. Recent EO foundation models have demonstrated greater flexibility in handling diverse pretraining data~\cite{Bastani23}, sensing modalities~\cite{Astruc25}, and spatial~\cite{Li26,Reed23} and spectral~\cite{Ji26} characteristics. Nevertheless, these approaches still face challenges in adapting feature encoding to diverse physical observation characteristics, making it difficult to simultaneously capture shared cross-modal patterns and preserve modality-specific information.

To address these challenges, we introduce \textbf{HeteroST-100M}, a large-scale spatiotemporal pretraining dataset comprising approximately 100 million image patches from eight distinct EO data sources. It integrates spatially aligned observations covering visible and multispectral imagery, satellite time series, synthetic aperture radar (SAR), and digital elevation models (DEM), across an area of approximately 40,000 km². The dataset encompasses seven spatial resolution levels ranging from 0.5 to 30 m and exhibits substantial heterogeneity in temporal sampling, channel configurations, and product types, ranging from single-date imagery to weekly time series, 1–10 channels, and products including digital numbers, surface reflectance, and pre- and post-fusion imagery. HeteroST-100M provides a rich data foundation for scalable pretraining and unified representation learning across heterogeneous EO observations. Building on HeteroST-100M, \textbf{HeteroMix} is a metadata-conditioned mixture-of-experts framework for learning shared, modality-aware representations from heterogeneous EO observations. It uses channel-level descriptors of spatial resolution, observation type, and central wavelength to condition two complementary hypernetworks~\cite{Ha17}. The tokenization hypernetwork generates dynamic patch embedding kernels to accommodate varying band configurations and patch sizes. The routing hypernetwork uses aggregated channel descriptors to generate routing weights that score individual token features for expert selection within a shared Transformer encoder. Shared self-attention enables cross-modal interaction, while sparse expert\cite{Shazeer17} computation adapts feature processing to observation characteristics. Pretraining combines random modality and temporal sampling with band dropping and modality-wise masked reconstruction~\cite{He22} through a shared decoder, exposing the encoder to varied input configurations. Extensive experiments on the PANGAEA benchmark~\cite{Marsocci26} demonstrate that HeteroMix achieves superior performance across diverse downstream tasks while requiring fewer computational resources than larger state-of-the-art models. Our contributions are as follows:
\begin{itemize}
	\item We introduce HeteroST-100M, a large-scale spatiotemporal EO dataset that supports joint self-supervised learning across diverse modalities, spatial resolutions, and temporal sampling patterns;
	
	\item We present HeteroMix, a metadata-conditioned mixture-of-experts architecture that learns shared, modality-aware representations by adapting tokenization and feature processing to heterogeneous observation properties.
	
	\item Extensive experiments demonstrate strong transferability across seen and unseen sensor configurations, outperforming larger state-of-the-art models with substantially fewer computational resources.
\end{itemize}

\begin{figure}[!t]
	\centering
	\includegraphics[width=\columnwidth]{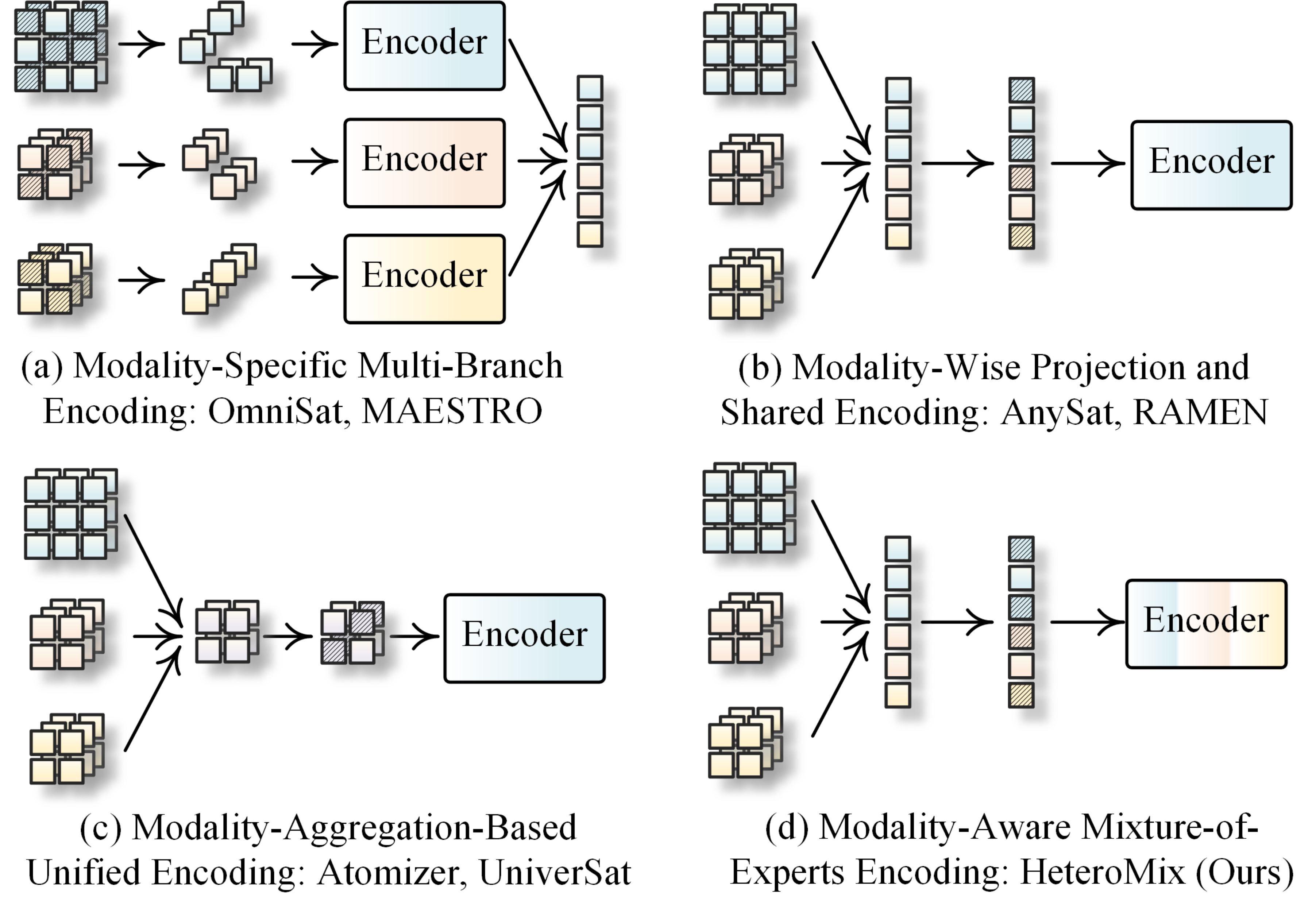}
	\caption{\textbf{Comparison of multimodal encoding paradigms in remote sensing foundation models.} (a) Independent modality encoders followed by feature fusion. (b) Modality-specific projections followed by shared encoding. (c) Shared-latent modality aggregation into unified tokens before encoding. (d) Modality-aware mixture-of-experts for joint modeling of shared and modality-specific features.}
	\label{fig:fig2}
\end{figure}

\section{Related work}
\label{sec:relat}

In this section, we provide an overview of multimodal EO datasets and review multimodal encoding paradigms in remote sensing foundation models.

\paragraph{Multimodal spatiotemporal EO Datasets.}
Large-scale multimodal spatiotemporal EO datasets have become essential for learning generalizable representations from heterogeneous observations. However, truly multimodal spatiotemporal datasets involving multiple sensors are still relatively rare. Some datasets provide data from different sensors over non-overlapping regions, resulting in no spatial alignment across modalities~\cite{Mendieta23}. Some other datasets are limited to either single-date imagery~\cite{Schmitt19,Nedungadi24} or time-series observations~\cite{Garnot21,Toker22}. FLAIR-HUB~\cite{Garioud26} integrates six spatially aligned EO data sources, including aerial imagery, SPOT, Sentinel-1/2 time series, elevation data, and historical aerial imagery. However, its diversity in spatial resolution levels, temporal sampling patterns, and product types remains relatively limited.

\paragraph{Modality-Specific Multi-Branch Encoding.}
The abundance of unlabeled remote sensing data has driven the development of self-supervised learning in Earth observation. Early approaches primarily relied on contrastive learning~\cite{Ayush21,Manas21,Wang24}, while subsequent studies explored generative pretraining through masked image modeling, particularly masked autoencoders (MAE)~\cite{Cong22,Reed23,Bountos25,Hong24}. However, many of these methods were designed for specific modalities, spatial resolutions, channel configurations, or temporal settings, limiting their flexibility in handling heterogeneous EO observations. To address these limitations, several multimodal EO foundation models have adopted modality-specific encoding branches to process diverse sensor inputs. For instance, OmniSat \cite{Astruc24} integrates dedicated modality encoders through attention-based fusion, while SkySense \cite{Guo24} uses separate spatial encoders for high-resolution optical, multispectral, and SAR imagery. MAESTRO~\cite{Labatie26} employs modality-specific tokenizers and grouped encoders, combining early fusion across temporal observations and similar modalities with late fusion across dissimilar modalities. Despite their effectiveness in capturing modality-specific features, these architectures rely on predefined encoding branches, often requiring architectural modifications and additional training to accommodate new sensors or modalities.

\paragraph{Modality-Wise Projection and Shared Encoding.}
To reduce the redundancy of modality-specific encoders, recent EO foundation models have explored modality-wise projection followed by shared Transformer encoding. AnySat \cite{Astruc25} combines a scale-adaptive spatial encoder with a joint-embedding predictive architecture to enable self-supervised learning from highly heterogeneous EO data, but introduce modality-specific projectors reducing generalization capabilities of the model. RAMEN \cite{Houdre26} introduces channel-conditioned projection and adjustable spatial resampling to accommodate heterogeneous sensor inputs within a unified Transformer encoder, but mapping all modalities to a common spatial grid introduces a trade-off between preserving fine spatial details and controlling computational cost. Overall, these methods promote cross-modal knowledge sharing, but lack explicit mechanisms for learning modality-specific features within shared encoders.

\paragraph{Modality-Aggregation-Based Unified Encoding.}
Recent approaches have explored modality-agnostic encoding by aggregating heterogeneous observations into dense spatial representations. Atomizer \cite{Turckheim25} represents EO images as sets of scalar observations enriched with physical metadata and uses cross-attention to aggregate them into latent representations. UniverSat \cite{Perron26} introduces a universal patch encoder that progressively aggregates spatial, spectral, and temporal information through axial cross-attention with shared weights. These approaches improve flexibility across diverse sensor configurations. However, these approaches rely on shared feature transformations, limiting their ability to adaptively capture modality-specific characteristics.

\section{Method}
\label{sec:method}

In this section, we first introduce the HeteroST-100M dataset in Sec.~\ref{sec:heterost-100m}, followed by the HeteroMix architecture in Sec.~\ref{sec:heteromix}. Then, we describe the self-supervised pretraining strategy in Sec.~\ref{sec:selftrain}.

\subsection{HeteroST-100M}
\label{sec:heterost-100m}

HeteroST-100M contains data from approximately 600,000 geographic locations across four major Chinese cities—Shanghai, Nanjing, Hangzhou, and Hefei—covering a total area of approximately 40,000 km². Each location spans a spatial extent of 256 × 256 m², collectively comprising nearly 100 million image patches. As illustrated in Fig.~\ref{fig:fig3}, the dataset integrates spatially aligned observations from eight distinct EO data sources, including optical, multispectral, SAR, and elevation data. It encompasses seven spatial resolution levels ranging from 0.5 to 30 m, diverse temporal sampling patterns, and multiple product types, including DN, surface reflectance, and pre- and post-fusion imagery. These observations span a wide range of landscapes, providing rich spatial and temporal diversity for large-scale pretraining. Some modalities were preprocessed through atmospheric correction~\cite{Wilson13,Inness19}, geometric correction~\cite{Tao01}, and image fusion~\cite{Aiazzi07} to improve radiometric and geometric quality. All modalities were spatially co-registered~\cite{Scheffler17} and manually inspected to ensure spatial consistency across heterogeneous observations. Additionally, cloud contamination in GF-series imagery was manually annotated at the image-patch level, while cloud and snow masks were provided for Sentinel-2 observations. Low-quality samples were further excluded to improve overall dataset quality.

\subsection{HeteroMix}
\label{sec:heteromix}

\paragraph{Overall Architecture.}

\begin{figure*}[t]
	\centering
	\includegraphics[width=\textwidth]{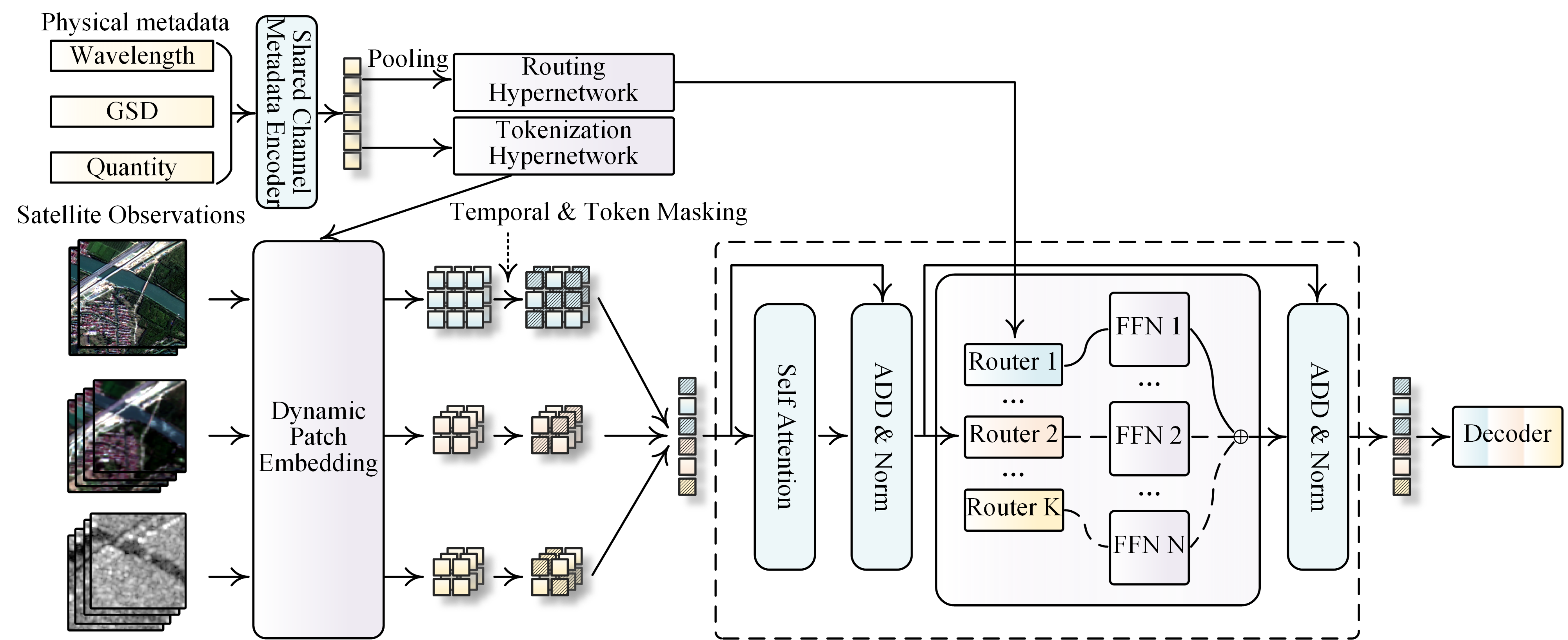}
	\caption{\textbf{Overview of HeteroMix.} Physical observation metadata conditions two hypernetworks that generate dynamic patch embedding kernels and expert routing weights. Heterogeneous observations are mapped into a shared token space, while metadata and token content jointly determine expert selection within the shared Transformer encoder. During self-supervised pretraining, modality-wise masking and band dropping produce partial inputs, and a shared decoder reconstructs the masked observations.}
	\label{fig:fig4}
\end{figure*}

As illustrated in Fig.~\ref{fig:fig4}, HeteroMix combines metadata-conditioned tokenization with sparse expert computation to learn shared, modality-aware representations from heterogeneous EO observations. A tokenization hypernetwork converts channel-level metadata into dynamic patch embedding kernels, accommodating different spectral configurations and patch sizes. The resulting tokens are jointly processed by a shared Transformer encoder, where a routing hypernetwork conditions expert selection on both observation metadata and token content. This design couples cross-modal feature sharing with observation-adaptive computation.

\paragraph{Channel Metadata Encoding.}
For an observation $\mathbf{X}_m$ from modality $m$, each
available channel $c \in \mathcal{C}_m$ is described by
$\mathbf{d}_{m,c}=(g_{m,c},q_{m,c},\lambda_{m,c})$,
representing its ground sampling distance, physical quantity
or observation type, and central wavelength, respectively.
Continuous descriptors are encoded using log-space Fourier
features:
\begin{equation}
	\gamma_j(x)=
	\left[
	\nu(x)\sin\!\left(\boldsymbol{\omega}_j s(x)\right);
	\nu(x)\cos\!\left(\boldsymbol{\omega}_j s(x)\right);
	\nu(x)
	\right].
	\label{eq:metadata_fourier}
\end{equation}
where $j \in \{g,\lambda\}$ indexes the continuous fields,
$\boldsymbol{\omega}_j$ contains learnable frequencies, and
$\nu(x)$ indicates whether the descriptor is available.
Here, $s(x)$ is the logarithm of a known value expressed
in metres, and zero otherwise.

A shared encoder combines these features with a learned
observation-type embedding and models interactions among
available channels:
\begin{equation}
	\begin{aligned}
		\mathbf{u}_{m,c}
		&=
		\mathcal{F}_{\mathrm{meta}}\!\left(
		\mathcal{F}_{\mathrm{cont}}\!\left[
		\gamma_g(g_{m,c});
		\gamma_\lambda(\lambda_{m,c})
		\right]
		+ \operatorname{Emb}_q(q_{m,c})
		\right),\\
		\mathbf{E}_m
		&=
		\mathcal{T}_{\mathrm{ch}}\!\left(
		[\mathbf{u}_{m,c}]_{c\in\mathcal{C}_m}
		\right).
	\end{aligned}
	\label{eq:channel_metadata_encoding}
\end{equation}
Here, $\mathcal{F}_{\mathrm{cont}}$ projects continuous
features, $\mathcal{F}_{\mathrm{meta}}$ refines the fused
representation, and $\mathcal{T}_{\mathrm{ch}}$ applies
self-attention across available channels. The resulting
descriptors
$\mathbf{E}_m=[\mathbf{e}_{m,c}]_{c\in\mathcal{C}_m}$
provide a common conditioning interface for tokenization
and routing.

\paragraph{Metadata-Conditioned Dynamic Patch Embedding.}
To accommodate heterogeneous inputs without sensor-specific
projection branches, HeteroMix generates channel-specific
embedding kernels from a shared bank of learnable
convolutional bases. The tokenization hypernetwork predicts
bounded combination coefficients from each channel descriptor:
\begin{equation}
	\boldsymbol{\alpha}_{m,c}
	=
	\frac{
		\tanh\!\left(
		\mathcal{H}_{\mathrm{tok}}(\mathbf{e}_{m,c})
		\right)
	}{\sqrt{K_p}}.
	\label{eq:tokenization_coefficients}
\end{equation}
where $K_p$ is the number of kernel bases. Given a selected
patch size $p_m$, the channel-specific kernel is constructed as
\begin{equation}
	\mathbf{W}_{m,c}^{(p_m)}
	=
	\frac{1}{\sqrt{|\mathcal{C}_m|}}
	\sum_{k=1}^{K_p}
	\alpha_{m,c,k}\,
	\mathcal{R}_{p_m}(\mathbf{B}_k).
	\label{eq:dynamic_patch_kernel}
\end{equation}
where $\{\mathbf{B}_k\}_{k=1}^{K_p}$ are canonical kernel
bases and $\mathcal{R}_{p_m}$ adapts their spatial size
through a fixed pseudoinverse-based transformation.
The channel-count normalization controls the scale of the
combined projection across different input configurations.

Stacking the channel kernels defines a dynamic convolution:
\begin{equation}
	\begin{aligned}
		\mathbf{F}_m
		&=
		\operatorname{LN}\!\left(
		\operatorname{Conv}_{p_m}\!
		\left[
		\mathbf{X}_m;
		\mathbf{W}_m^{(p_m)},\mathbf{b}_m
		\right]
		\right),\\
		\mathbf{Z}_m
		&=
		\operatorname{Flatten}(\mathbf{F}_m)
		+\mathbf{P}^{\mathrm{sp}}_m
		+\mathbf{P}^{\mathrm{temp}}_m
		+\mathbf{P}^{\mathrm{meta}}_m .
	\end{aligned}
	\label{eq:dynamic_image_tokens}
\end{equation}
Here, $\operatorname{Conv}_{p_m}$ uses stride $p_m$,
$\mathbf{b}_m$ is generated from pooled channel descriptors,
and the three encoding terms retain spatial, temporal,
and metadata-derived observation context.
The resulting sequence
$\mathbf{Z}_m\in\mathbb{R}^{N_m\times D}$
has a common feature dimension across inputs.

All modalities share the kernel bases and weight-generation
network, while their embedding kernels adapt to channel
metadata. Each modality retains its own patch size and
spatial token grid, allowing heterogeneous observations
to share a feature dimension without imposing a common
spatial sampling grid.

\paragraph{Metadata-Conditioned Expert Routing.}
HeteroMix extends metadata conditioning from input
tokenization to feature processing within the shared
encoder. Available channel descriptors are pooled into
an observation-level descriptor:
\begin{equation}
	\bar{\mathbf{e}}_m
	=
	\frac{1}{|\mathcal{C}_m|}
	\sum_{c\in\mathcal{C}_m}\mathbf{e}_{m,c}.
	\label{eq:pooled_channel_metadata}
\end{equation}
A routing hypernetwork uses this descriptor to construct
a low-rank routing matrix:
\begin{equation}
	\begin{aligned}
		\boldsymbol{\beta}_m
		&=
		\frac{
			\tanh\!\left(
			\mathcal{H}_{\mathrm{route}}\!
			\left(\operatorname{LN}(\bar{\mathbf{e}}_m)\right)
			\right)
		}{\sqrt{K_r}},\\
		\mathbf{A}_m
		&=
		\sum_{k=1}^{K_r}\beta_{m,k}\mathbf{A}_k .
	\end{aligned}
	\label{eq:metadata_routing_matrix}
\end{equation}
where $\mathbf{A}_k\in\mathbb{R}^{r\times E}$ are shared
routing bases, $r$ is the routing rank, and $E$ denotes
the number of experts.

Let $\tilde{\mathbf{h}}^{(\ell)}_t$ denote the representation
of token $t$ after the shared self-attention sublayer
at layer $\ell$. Expert probabilities are computed as
\begin{equation}
	\begin{aligned}
		\mathbf{v}^{(\ell)}_t
		&=
		\operatorname{LN}\!
		\left(\tilde{\mathbf{h}}^{(\ell)}_t\right),\\
		\boldsymbol{\pi}^{(\ell)}_t
		&=
		\operatorname{softmax}\!\left[
		\mathcal{N}\!\left(
		\frac{
			\phi(\mathbf{v}^{(\ell)}_t)\,
			\mathbf{A}_{m(t)}
		}{\sqrt{r}}
		\right)
		\right].
	\end{aligned}
	\label{eq:metadata_expert_probabilities}
\end{equation}
Here, $\phi$ is a shared low-rank projection,
$m(t)$ identifies the associated observation, and
$\mathcal{N}$ centers expert scores and normalizes
their root-mean-square magnitude.

Top-1 routing selects one expert per token:
\begin{equation}
	\begin{aligned}
		e_t^{(\ell)}
		&=
		\arg\max_e \pi_{t,e}^{(\ell)},\\
		\mathbf{h}^{(\ell+1)}_tX
		&=
		\tilde{\mathbf{h}}^{(\ell)}_t
		+a_t^{(\ell)}
		\pi_{t,e_t^{(\ell)}}^{(\ell)}
		\mathcal{E}_{e_t^{(\ell)}}^{(\ell)}
		\!\left(\mathbf{v}^{(\ell)}_t\right).
	\end{aligned}
	\label{eq:sparse_expert_update}
\end{equation}
where $\mathcal{E}_e^{(\ell)}$ is the expert feed-forward
network and $a_t^{(\ell)}\in\{0,1\}$ indicates whether
the selected route is retained under expert capacity
constraints.

The routing hypernetwork and routing bases are shared
across MoE layers, while each layer maintains independently
learned expert feed-forward networks. Metadata therefore
conditions how token content is evaluated without
prescribing a fixed modality-to-expert assignment.
Tokens from the same modality can select different experts
according to their content and intermediate representations.
Together, shared self-attention enables cross-modal
interaction, while sparse expert selection provides explicit
parameter specialization within a unified encoding
architecture.

\subsection{Self-supervised training}
\label{sec:selftrain}

HeteroMix is pretrained with a multimodal masked autoencoding objective, reconstructing sampled observations from a subset of visible tokens. This objective encourages the encoder to capture spatial structure, temporal dependencies, and complementary information across modalities.

\paragraph{Observation Sampling and Masking.}
At each iteration, a random subset of available modality groups and temporal observations is selected, together with modality-specific patch sizes. The sampled configurations include single-modality and single-date inputs, exposing the model to varying observation availability.

Temporal structured masking and random token masking are combined to hide approximately $90\%$ of valid tokens independently within each selected modality. Band dropping further varies the spectral input while retaining all available channels as reconstruction targets. This strategy combines learning from partial observations with coverage of heterogeneous input configurations.

\paragraph{Shared Reconstruction.}
Visible tokens are jointly processed by the encoder. Their representations are then combined with learned mask tokens and corresponding positional and metadata encodings in a shared Transformer decoder. Lightweight output heads reconstruct masked patches at their original spatial, channel, and temporal dimensions. The decoder is used only during pretraining.

\paragraph{Training Objective.}
The model is supervised by an L1 reconstruction loss over masked patches, together with an expert load-balancing regularizer:
\begin{equation}
	\mathcal{L}
	=
	\frac{
		\sum_m \sum_{i \in \mathcal{M}_m}
		\ell_1\!\left(
		\hat{\mathbf{x}}_{m,i},
		\tilde{\mathbf{x}}_{m,i}
		\right)
	}{
		\sum_m |\mathcal{M}_m|
	}
	+
	\lambda_{\mathrm{bal}}\mathcal{L}_{\mathrm{bal}}.
\end{equation}
where $\mathcal{M}_m$ denotes the masked valid patches of modality $m$, $\tilde{\mathbf{x}}_{m,i}$ is the normalized target, and $\ell_1$ averages absolute errors within each patch. $\mathcal{L}_{\mathrm{bal}}$ discourages excessive concentration of routing assignments across experts.

\begin{table*}[t]
	\centering
	\small
	\setlength{\tabcolsep}{4pt}
	\renewcommand{\arraystretch}{1.08}
	\caption{PANGAEA~\cite{Marsocci26} benchmark results on 6 EO downstream tasks. The best model per column is highlighted in bold, the second best is underscored. We indicate unimodal datasets with $^{*}$. Encoders are frozen for pretrained models.}
	\label{tab:tab1}
	\resizebox{\textwidth}{!}{
		\begin{tabular}{l c *{8}{c} | c c}
			\toprule
			Model & Model size
			& BurnSr$^{*}$~\cite{Jakubik23}
			& PASTIS~\cite{Garnot21}
			& Sen1F11~\cite{Rambour20}
			& DEN$^{*}$~\cite{Toker22}
			& CTM-SS~\cite{Rustowicz19}
			& AI4Farms$^{*}$~\cite{Persello23}
			& Avg. Rank \\
			\midrule
			
			CROMA~\cite{Fuller23} & Large
			& 82.4
			& 32.3
			& 90.9
			& 38.3
			& 49.4
			& 25.7
			& 6.9 \\
			
			DOFA~\cite{Xiong24} & Base
			& 80.6
			& 30.0
			& 89.4
			& 39.3
			& 51.3
			& 27.1
			& 8.0 \\
			
			GFM-Swin~\cite{Mendieta23} & Base
			& 76.9
			& 21.2
			& 72.6
			& 34.1
			& 47.0
			& 27.2
			& 12.8 \\
			
			Prithvi 1.0 100M~\cite{Szwarcman26} & Base
			& 83.6
			& 33.9
			& 90.4
			& 27.9
			& 43.1
			& 26.9
			& 9.5 \\
			
			RemoteCLIP~\cite{Liu24} & Base
			& 76.6
			& 18.2
			& 74.3
			& 31.8
			& 52.1
			& 25.1
			& 13.4 \\
			
			SatlasNet~\cite{Bastani23} & Base
			& 80.0
			& 17.5
			& 90.3
			& 36.3
			& 47.0
			& 25.1
			& 11.8 \\
			
			Scale-MAE~\cite{Reed23} & Large
			& 76.7
			& 24.6
			& 74.1
			& 35.1
			& 25.4
			& 21.5
			& 14.7 \\
			
			SpectralGPT~\cite{Hong24} & Base
			& 80.5
			& 35.4
			& 89.1
			& 37.9
			& 47.0
			& 26.8
			& 9.3 \\
			
			S.-S12-MoCo~\cite{He20} & Small
			& 81.6
			& 34.5
			& 89.3
			& 35.4
			& 48.6
			& 25.4
			& 9.8 \\
			
			S.-S12-DINO~\cite{Caron21} & Small
			& 81.7
			& 36.2
			& 88.6
			& 34.8
			& 48.7
			& 25.6
			& 9.7 \\
			
			S.-S12-MAE~\cite{He22} & Small
			& 81.9
			& 32.0
			& 87.8
			& 34.1
			& 45.8
			& 24.7
			& 12.5 \\
			
			S.-S12-Data2Vec~\cite{Baevski22} & Small
			& 81.9
			& 34.3
			& 88.2
			& 35.9
			& 54.0
			& 24.2
			& 9.6 \\
			
			TerraMindv1-B~\cite{Jakubik25} & Base
			& 82.4
			& 40.5
			& 90.6
			& 37.9
			& \underline{55.8}
			& 28.1
			& 4.6 \\
			
			TerraMindv1-L~\cite{Jakubik25} & Large
			& 82.9
			& \underline{43.1}
			& 90.8
			& 37.9
			& 55.0
			& 27.5
			& 4.0 \\
			
			SMARTIES-B~\cite{Sumbul25} & Base
			& 82.8
			& -
			& -
			& 38.5
			& -
			& -
			& 4.5 \\
			
			RAMEN~\cite{Houdre26} & Base
			& \textbf{85.0}
			& 42.3
			& \underline{91.0}
			& \underline{39.8}
			& 53.3
			& \textbf{38.8}
			& \underline{2.3} \\
			
			\midrule
			\textbf{HeteroMix (ours)} & Base
			& \underline{84.9}
			& \textbf{46.5}
			& \textbf{91.1}
			& \textbf{40.8}
			& \textbf{57.3}
			& \underline{37.0}
			& \textbf{1.3} \\
			
			\bottomrule
		\end{tabular}
	}
\end{table*}

\begin{figure*}[t]
	\centering
	\includegraphics[width=\textwidth]{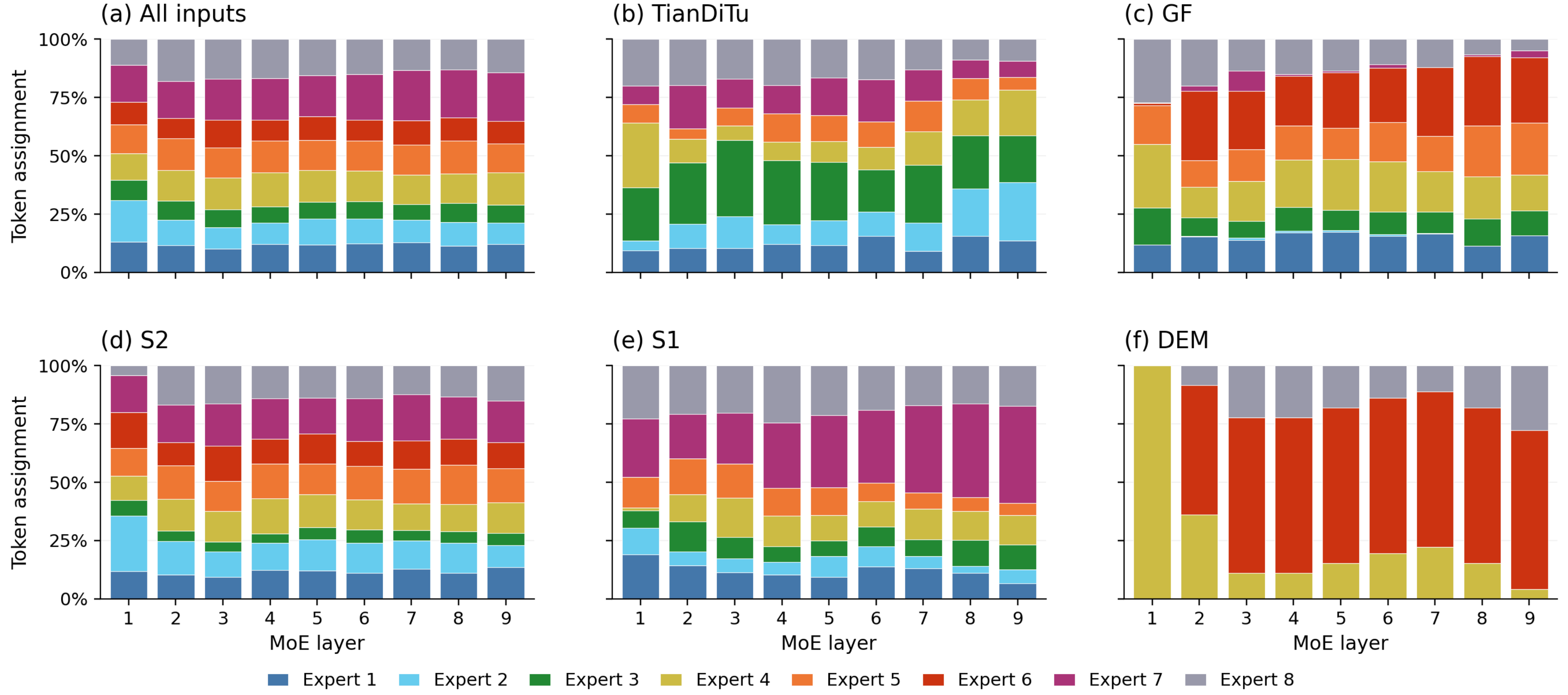}
	\caption{\textbf{Layer-wise expert routing distributions in HeteroMix.} Stacked bars show the proportions of valid visible tokens assigned to each of the eight experts across nine MoE layers. Colors consistently denote expert indices; experts with the same index in different layers have distinct parameters.}
	\label{fig:fig5}
\end{figure*}

\section{Experiments}
\label{sec:exper}

We first introduce the implementation details (Sec.~\ref{sec:experimental setup}), then present the experimental results and analysis (Sec.~\ref{sec:results and analysis}). Finally, we conduct ablation studies to examine the contributions of key components (Sec.~\ref{sec:ablation study}).

\subsection{Experimental setup}
\label{sec:experimental setup}

\paragraph{Training Set.}
HeteroMix is pretrained on HeteroST-100M, a heterogeneous spatiotemporal EO corpus assembled from eight data sources: TianDiTu, Gaofen-1, Gaofen-2, Gaofen-6, Gaofen-7, Sentinel-2, Sentinel-1, and Copernicus DEM. The corpus combines spatially co-located optical imagery, SAR observations, and elevation data, spanning diverse spatial resolutions, temporal sampling patterns, and product types. A single model is trained across these heterogeneous observations using their associated physical metadata.

\paragraph{Pretraining Hyperparameters.}
HeteroMix adopts a ViT-Base backbone~\cite{Dosovitskiy21} augmented with metadata-conditioned MoE layers. The first nine layers contain eight-expert MoE modules with Top-1 routing and a capacity factor of 1.5. The shared reconstruction decoder contains four layers with a hidden dimension of 512. The modality-wise masking ratio is set to $90\%$, and the load-balancing loss weight is $0.01$.

Pretraining runs for 100 epochs on two NVIDIA RTX PRO 6000 Blackwell GPUs.
Each epoch uses a newly sampled subset comprising approximately $15\%$ of the training data.
The effective batch size is 128, obtained with 32 samples per GPU and two gradient accumulation steps.
AdamW is used with a base learning rate of $\mathrm{lr}=1\times10^{-4}$,
linearly scaled by $128/48$ to a peak learning rate of $2.67\times10^{-4}$,
a weight decay of $0.05$, and momentum parameters $(0.9,0.99)$.
The learning rate is warmed up for 10 epochs and subsequently decayed with a cosine schedule.

\paragraph{Evaluation Protocol.}
We evaluate HeteroMix on six downstream datasets from the PANGAEA benchmark~\cite{Marsocci26}, including BurnSR, PASTIS, Sen1Flood11, DEN, CTM-SS, and AI4Farms. These datasets cover diverse EO applications, including burned area mapping, agricultural monitoring, flood detection, and land cover mapping. They span heterogeneous sensing modalities, spatial resolutions, and temporal characteristics, providing a comprehensive evaluation of cross-modal representation learning and transferability. For fair comparison, we follow the standardized PANGAEA evaluation protocol and use the corresponding dataset splits. The pretrained encoder is kept frozen during downstream evaluation. For single-date tasks, the extracted features are directly fed into a UPerNet~\cite{Xiao18} decoder, whereas for multi-temporal tasks, a Lightweight Temporal Attention Encoder (L-TAE)~\cite{Garnot20} is employed to aggregate temporal features before UPerNet decoding. For large input images, random cropping is applied to accommodate GPU memory constraints. We report the mean Intersection over Union (mIoU) for each dataset and the average rank across all six datasets, with lower average rank indicating better overall performance.

\subsection{Results and analysis}
\label{sec:results and analysis}

\paragraph{Overall Performance.}
Tab.~\ref{tab:tab1} compares HeteroMix with state-of-the-art EO foundation models and self-supervised baselines across six semantic segmentation datasets from PANGAEA. HeteroMix supports diverse combinations of modalities and temporal observations. BurnSR and AI4Farms involve single-modal, single-date inputs, while DEN contains single-modal time series. Sen1Floods11 uses multimodal single-date observations, whereas PASTIS and CTM-SS involve multimodal time series. HeteroMix achieves the best average rank of 1.3, outperforming all competing methods. Specifically, HeteroMix ranks first on four datasets, including PASTIS (46.5), Sen1Flood11 (91.1), DEN (40.8), and CTM-SS (57.3), while achieving the second-best results on BurnSR (84.9) and AI4Farms (37.0). Notably, despite using a Base-sized model, HeteroMix consistently outperforms the larger TerraMindv1-L across all six datasets. These results demonstrate the effectiveness of HeteroMix in learning transferable representations from heterogeneous EO observations.

Compared with RAMEN, HeteroMix achieves higher mIoU on four out of six datasets, with notable improvements on PASTIS (+4.2), CTM-SS (+4.0), and DEN (+1.0). It also achieves marginal improvements on Sen1Flood11 (+0.1), demonstrating its effectiveness across diverse sensing modalities and application scenarios. Although RAMEN performs slightly better on BurnSR and AI4Farms, HeteroMix maintains the best overall average rank, indicating more consistent performance across the evaluated tasks. These results highlight the benefits of metadata-conditioned dynamic patch embedding and modality-aware expert routing for learning transferable representations across heterogeneous EO observations.

\paragraph{Expert Routing Analysis.}
The stacked distributions reveal modality-dependent routing patterns across MoE layers on the sampled validation subset. Overall, token assignments remain distributed across all eight experts, while individual modalities exhibit distinct preferences. S1 shows more concentrated assignments in deeper layers, whereas S2 maintains a comparatively dispersed distribution. TianDiTu and GF exhibit different layer-wise preferences, and DEM displays particularly concentrated assignments. Within individual layers, multiple modalities select overlapping sets of experts, indicating shared expert utilization alongside modality-dependent routing. These observations are consistent with the intended balance between shared computation and modality-aware processing.

\subsection{Ablation study}
\label{sec:ablation study}

\begin{table}[t]
	\centering
	\small
	\setlength{\tabcolsep}{5pt}
	\caption{Ablation study of metadata-conditioned tokenization and routing on AI4Farms.}
	\label{tab:metadata_ablation}
	\begin{tabular}{lccc}
		\toprule
		Variant & Tokenization & Routing & mIoU (\%) \\
		\midrule
		Full HeteroMix & \checkmark & \checkmark & \textbf{31.3} \\
		w/o Routing Cond. & \checkmark & $\times$ & 28.0 \\
		w/o Tokenization Cond. & $\times$ & \checkmark & 28.6 \\
		\bottomrule
	\end{tabular}
\end{table}

\paragraph{Effect of Metadata Conditioning.}
Tab.~\ref{tab:metadata_ablation} shows two controlled ablations examine the contribution of physical metadata to tokenization and expert routing. \textit{Without routing conditioning}, a constant descriptor replaces the router's metadata input, preserving content-dependent expert selection while making the generated routing weights independent of observation metadata. \textit{Without tokenization conditioning}, metadata-generated projection coefficients and bias are replaced with learned channel-index coefficients and a shared bias, retaining the resizable kernel bases and support for variable patch sizes. Models in the table are trained according to training recipe in Sec.~\ref{sec:experimental setup} but only for 15 epochs, followed by frozen-encoder evaluation on AI4SmallFarms using UPerNet with 15-epoch downstream learning-rate schedule. The full model achieves 31.3\% test mIoU, compared with 28.0\% without routing conditioning and 28.6\% without tokenization conditioning. These results suggest that metadata conditioning in both components benefits transfer performance under this limited training budget.

\begin{table}
	\caption{Comparison of Pretraining Computational Costs Across EO Foundation Models.}
	\label{tab:tab3}
	\centering
	\begin{tabular}{@{}lc@{}}
		\toprule
		Modal & Pretraining efficiency (GPU-hours) \\
		\midrule
		TerraMind-B & 4608 \\
		TerraMind-L & 7680 \\
		RAMEN & 800 \\
		UniverSat & 240 \\
		\midrule
		\textbf{HeteroMix(ours)} & \textbf{163} \\		
		\bottomrule
	\end{tabular}
\end{table}

\paragraph{Pretraining efficiency}
HeteroMix requires only 163 GPU-hours for pretraining, representing a substantially lower reported computational budget than existing EO foundation models. Specifically, RAMEN (800 GPU-hours), TerraMind-Base (4,608 GPU-hours), and TerraMind-Large (7,680 GPU-hours) require approximately 4.9$\times$, 28.3$\times$, and 47.1$\times$ as many GPU-hours, respectively. These results highlight the modest pretraining budget required by HeteroMix to learn transferable representations from heterogeneous EO observations.

\section{Conclusion}
\label{sec:conclusion}

In this work, we introduced HeteroST-100M, a large-scale spatiotemporal pretraining dataset comprising approximately 100 million image patches from eight EO data sources, covering diverse spatial resolutions, temporal sampling patterns, and product types. Building on this dataset, we proposed HeteroMix, a metadata-conditioned mixture-of-experts framework that dynamically adapts patch embedding and expert routing according to physical observation properties. Through multimodal masked reconstruction, HeteroMix learns unified representations while preserving modality-specific characteristics. Extensive experiments on six PANGAEA downstream datasets demonstrate its strong transferability across diverse sensor configurations and observation settings, achieving the best average rank and outperforming larger state-of-the-art models. Notably, HeteroMix achieves these results with substantially lower pretraining computational costs, demonstrating its efficiency. These findings highlight the potential of metadata-conditioned expert specialization for learning generalizable representations from heterogeneous EO data.

{
    \small
    \bibliographystyle{ieeenat_fullname}
    \bibliography{main}
}

\clearpage
\maketitlesupplementary

\captionsetup[table]{
	justification=justified,
	singlelinecheck=false
}

This supplementary material provides additional details
and analyses of HeteroST-100M and HeteroMix.
Section~\ref{sec:supp_data} describes the dataset sources,
geographic coverage, preprocessing, and quality control.
Section~\ref{sec:supp_architecture} details the model
architecture, pretraining procedure, and downstream
evaluation protocol.
Section~\ref{sec:supp_reproducibility} outlines the code
and data release plan.
Finally, Section~\ref{sec:supp_analysis} examines transfer
to unseen sensors and products, alongside adaptability
to different modal, spectral, spatial, and temporal
configurations.

\appendix

\setcounter{table}{0}
\setcounter{figure}{0}
\renewcommand{\thetable}{\Alph{table}}
\renewcommand{\thefigure}{\Alph{figure}}

\renewcommand{\theHtable}{supp.\arabic{table}}
\renewcommand{\theHfigure}{supp.\arabic{figure}}

\section{Dataset Details}
\label{sec:supp_data}

\begin{table*}[t]
	\centering
	\small
	\setlength{\tabcolsep}{4pt}
	\renewcommand{\arraystretch}{1.15}
	\caption{\textbf{Detailed statistics of HeteroST-100M.} We report spatial coverage, data volume, image sizes, token patch sizes, and spatial, temporal, and spectral characteristics.\\\textbf{loc}: locations, \textbf{pat}: patches, \textbf{img}: image, \textbf{ts}: time series, \textbf{Gpix} represents $10^9$ spatial pixels.}
	\label{tab:tab4}
	\resizebox{\textwidth}{!}{%
		\begin{tabular}{l c c c c c c}
			\toprule
			\multirow[c]{2}{*}{Data sources}
			& \multirow[c]{2}{*}{Extent}
			& \multirow[c]{2}{*}{\makecell[c]{Image Size ($I$)\\Patch Size ($P$)}}
			& \multirow[c]{2}{*}{\makecell[c]{Modalities\\Products}}
			& \multicolumn{3}{c}{Resolution} \\
			\cmidrule(lr){5-7}
			& & & &
			Spatial ($R$)
			& Temporal ($T$)
			& Spectral ($C$) \\
			\midrule
			
			TianDiTu
			& \makecell{0.58M loc $\cdot$ 0.58M pat $\cdot$ img\\38,091 km$^2$ $\cdot$ 152 GPix}
			& \makecell{$I=512$\\$P\in\{16,32\}$}
			& Optical RGB & 0.5 m & 1 & 3 \\
			\midrule
			
			GF1
			& \makecell{0.57M loc $\cdot$ 5.71M pat $\cdot$ ts\\37,198 km$^2$ $\cdot$ 58 GPix}
			& \makecell{$I=128/32$\\$P\in\{1,2,4,8\}$}
			& \makecell{MS/PAN/FUSION\\SR/DN} & 2/8 m & 1-6 & 4/1 \\
			\midrule
			
			GF2
			& \makecell{0.47M loc $\cdot$ 5.42M pat $\cdot$ ts\\30,695 km$^2$ $\cdot$ 222 GPix}
			& \makecell{$I=256/64$\\$P\in\{2,4,8,16\}$}
			& \makecell{MS/PAN/FUSION\\SR/DN} & 1/4 m & 1-5 & 4/1 \\
			\midrule
			
			GF6
			& \makecell{0.48M loc $\cdot$ 5.40M pat $\cdot$ ts\\31,503 km$^2$ $\cdot$ 55 GPix}
			& \makecell{$I=128/32$\\$P\in\{1,2,4,8\}$}
			& \makecell{MS/PAN/FUSION\\SR/DN} & 2/8 m & 1-6 & 4/1 \\
			\midrule
			
			GF7
			& \makecell{0.30M loc $\cdot$ 1.76M pat $\cdot$ ts\\19,973 km$^2$ $\cdot$ 72 GPix}
			& \makecell{$I=256/64$\\$P\in\{2,4,8,16\}$}
			& \makecell{MS/PAN/FUSION\\SR/DN} & 1/4 m & 1-3 & 4/1 \\
			\midrule
			
			Sentinel-1
			& \makecell{0.58M loc $\cdot$ 20.75M pat $\cdot$ ts\\37,989 km$^2$ $\cdot$ 14 GPix}
			& \makecell{$I=26$\\$P\in\{1,2\}$}
			& \makecell{VV VH} & 10 m & 1-60 & 2 \\
			\midrule
			
			Sentinel-2
			& \makecell{0.58M loc $\cdot$ 55.25M pat $\cdot$ ts\\38,091 km$^2$ $\cdot$ 37 GPix}
			& \makecell{$I=26$\\$P\in\{1,2\}$}
			& \makecell{MS SR} & 10 m & 72-146 & 10 \\
			\midrule
			
			Copernicus DEM
			& \makecell{0.58M loc $\cdot$0.58M pat $\cdot$ img\\38,091 km$^2$ $\cdot$ 0.05 GPix}
			& \makecell{$I=9$\\$P\in\{1\}$}
			& \makecell{DSM} & 30 m & 1 & 1 \\
			
			\bottomrule
		\end{tabular}%
	}
\end{table*}

\begin{figure*}[!t]
	\centering
	\includegraphics[width=\textwidth]{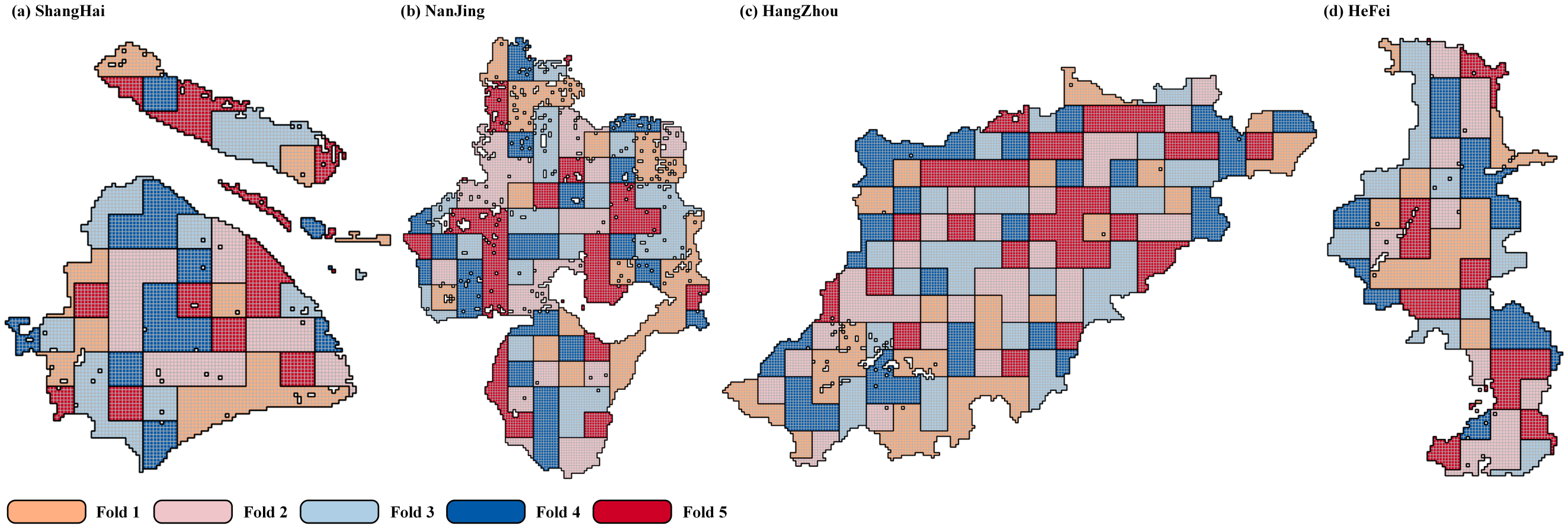}
	\caption{\textbf{Spatial coverage and five-fold partition of HeteroST-100M.}
		The four panels show the sampled regions in (a) Shanghai, (b) Nanjing, (c) Hangzhou, and (d) Hefei. Colours indicate fold assignments.}
	\label{fig:fig6}
\end{figure*}

\subsection{Data Sources and Geographic Coverage}

See Tab.~\ref{tab:tab4} for more details on the composition of HeteroST-100M. HeteroST-100M integrates eight data sources---TianDiTu, GF1, GF2, GF6, GF7, Sentinel-1, Sentinel-2, and Copernicus DEM---covering Shanghai, Nanjing, Hangzhou, and Hefei in the Yangtze River Delta region of China from 2024. Together, these sources provide approximately 100 million image patches across 0.58 million sampled locations, spanning 38,091~km$^{2}$. The dataset combines single images and time series across RGB, multispectral, panchromatic, SAR, and elevation data, with spatial resolutions ranging from 0.5 to 30~m, sequence lengths from 1 to 146 observations, and spectral configurations from 1 to 10 channels. Source-specific coverage ranges from 19,973 to 38,091~km$^{2}$. The inclusion of multiple sensors and product forms, including fusion products and SR/DN representations, further introduces diversity in spatial detail, temporal sampling, and radiometric characteristics.

\subsection{Preprocessing and Quality Control}

A key challenge in constructing HeteroST-100M is harmonizing heterogeneous observations from multiple sources. Differences in viewing geometry, spatial resolution, and geolocation, compounded by asynchronous acquisitions and seasonal variations, complicate their integration into a unified dataset. To address this challenge, we developed a processing toolchain supporting atmospheric correction~\cite{Wilson13,Inness19}, geometric correction~\cite{Tao01}, image fusion~\cite{Aiazzi07}, image registration~\cite{Scheffler17}, and batch generation of multimodal data cubes. All processing stages underwent manual quality inspection, and imagery that failed the quality checks was excluded. Cloud contamination in GF-series imagery was manually annotated at the image-patch level, while cloud and snow masks were provided for Sentinel-2 observations.

The resulting data cubes organize observations within a common geographic footprint of $256 \times 256$~m$^{2}$, establishing spatial correspondence across modalities while preserving source-specific spatial resolutions and temporal sampling patterns. This organization provides a reusable resource for large-scale multimodal pretraining and supports research on cross-modal fusion, spatial super-resolution, and missing-modality completion.

Fig.~\ref{fig:fig6} illustrates the spatial coverage and five-fold partition of HeteroST-100M across Shanghai, Nanjing, Hangzhou, and Hefei in the Yangtze River Delta. We organize the patches into 402 groups and assign each group in its entirety to one of five folds. Within each city, the assignment balances the number of patches across folds. This group-level partition preserves spatial grouping while maintaining approximately equal sample counts across folds. The default split reserves Fold~5 for validation and uses the remaining four folds for training, yielding 116,240 validation locations and 464,976 training locations.

\section{Architecture and Implementation Details}
\label{sec:supp_architecture}

\subsection{Metadata-Conditioned Tokenization and Routing}

A shared metadata encoder conditions both tokenization
and expert routing on channel-level descriptors of ground
sampling distance, physical quantity, and central wavelength.
SAR polarization is represented by the quantity embedding.
Continuous descriptors are encoded using eight learnable
Fourier frequencies and combined with quantity embeddings
into 128-dimensional representations. A single Transformer
layer with four attention heads models dependencies among
available channels.

The tokenization hypernetwork generates channel-specific
projection kernels by combining eight shared $16\times16$
kernel bases. Precomputed pseudoinverse maps derived from
bicubic interpolation adapt these kernels to different
patch sizes, allowing each input to retain its native
spatial resolution. During pretraining, patch sizes are
randomly selected from the product-specific candidates
in Table~\ref{tab:tab4}.

For expert routing, channel descriptors are averaged within
each observation and passed to a routing hypernetwork with
a hidden dimension of 256. The hypernetwork combines eight
routing bases to generate a $16\times8$ routing matrix, which
scores projected token features for Top-1 selection among
eight FFN experts. The routing hypernetwork and routing
bases are shared across MoE layers, while each layer
maintains independent expert FFNs. Batch-prioritized
routing uses a capacity factor of 1.5 during both training
and evaluation.

\subsection{Encoder and Reconstruction Decoder}

The encoder follows the ViT-Base~\cite{Dosovitskiy21} configuration, with 12 Transformer blocks, a hidden dimension of 768, 12 attention heads, and an FFN expansion ratio of four. The first nine blocks replace dense FFNs with eight-expert MoE~\cite{Shazeer17} layers using Top-1 routing, while the remaining three retain dense FFNs. Tokens from the selected observations are concatenated and jointly encoded.

The reconstruction decoder is a four-layer Transformer with a hidden dimension of 512, 16 attention heads, and an FFN expansion ratio of four. Projected encoder features and learned mask tokens form the decoder input. Product- and patch-size-specific linear heads reconstruct the corresponding pixel values.

Including the tokenizer and routing modules, the encoder contains 384.50M parameters across all experts. The tokenizer and router contribute 1.88M and 0.05M parameters, respectively. The decoder and reconstruction heads add 18.92M parameters, bringing the pretraining model to 403.42M parameters; these reconstruction components are discarded for downstream feature extraction.

\subsection{Input Sampling and Augmentation}

Each training example samples from five input groups: TianDiTu, GF, Sentinel-2, Sentinel-1, and DEM. We uniformly sample the number of available groups and then a subset of that size, excluding DEM-only inputs. For GF, one available satellite, acquisition, and product are selected. Sentinel-2 and Sentinel-1 provide up to 12 and four observations, respectively, sampled from temporal partitions. With probability 0.2, each selected group is restricted to a single observation.

Inputs are standardized using channel-wise statistics computed over the pretraining training and validation pools. Spatial flips and rotations are applied consistently across observations. Channel dropping is applied with probability 0.5, removing approximately half of a product's channels while retaining at least one. Reconstruction targets retain all available channels.

\subsection{Masking and Training Objective}

We mask approximately 90\% of valid tokens independently within each selected input group. Temporal masking is applied with probability 0.5, and spatial masking is adjusted to maintain the overall masking ratio.

Training combines masked reconstruction with expert load balancing:
\begin{equation}
	\mathcal{L}
	=
	\frac{\sum_m n_m \mathcal{L}^{(m)}_{\mathrm{rec}}}
	{\sum_m n_m}
	+ 0.01\,\mathcal{L}_{\mathrm{bal}},
\end{equation}
where $\mathcal{L}^{(m)}_{\mathrm{rec}}$ is the $L_1$ reconstruction loss on normalized targets for product $m$, and $n_m$ is its number of masked target tokens. The loss is evaluated only on valid observations and available channels.

\subsection{Optimization}

HeteroMix is trained from scratch for 100 epochs using AdamW with $(\beta_1,\beta_2)=(0.9,0.99)$, weight decay 0.05, and an effective batch size of 128. The learning rate increases linearly to $2.67\times10^{-4}$ over the first 10 epochs and then follows a cosine decay schedule. We use BF16 mixed precision and gradient clipping at 1.0. Each epoch samples 65,536 training locations, yielding 51,200 optimizer updates over the full training run.

\subsection{Downstream Evaluation}

We follow a PANGAEA-based frozen-encoder evaluation protocol~\cite{Marsocci26}, training a UPerNet~\cite{Xiao18} decoder on features extracted from encoder blocks 4, 6, 8, and 12. For temporal tasks, an L-TAE~\cite{Garnot20} module aggregates features across observations before spatial decoding.

The default downstream schedule uses 80 epochs, AdamW with a learning rate of $10^{-4}$ and weight decay 0.05, and a batch size of eight. The learning rate is reduced by a factor of ten at 60\% and 90\% of the training steps. We refer the readers to PANGAEA~\cite{Marsocci26} for detailed informations on the evaluation protocol.

Large scenes are processed using random training crops and sliding-window inference, with window predictions merged at the original scene resolution. Pretraining-specific input sampling, channel dropping, and masking are disabled during downstream feature extraction.

\section{Reproducibility}
\label{sec:supp_reproducibility}
We provide details of dataset construction, model architecture,
and training and evaluation protocols in the supplementary
material. The code and HeteroST-100M dataset are publicly available at \url{https://github.com/jinsun1999/HeteroMix} to facilitate reproducibility and
future research.

\section{Additional Analysis}
\label{sec:supp_analysis}

\begin{table}[t]
	\centering
	\small
	\setlength{\tabcolsep}{5pt}
	\renewcommand{\arraystretch}{1.12}
	\caption{\textbf{Unseen sensors and products performances.} mIoU (\%) and Avg.Rank on DynamicEarthNet, SpaceNet~7, and HLS BurnScars with the pretrained tokenizer and encoder frozen.}
	\label{tab:tab5}
	\begin{tabular}{l|ccc|c}
		\hline
		\multirow{2}{*}{Model}
		& \multicolumn{3}{c|}{\textbf{mIoU (Rank)}}
		& \multirow{2}{*}{Avg.Rank} \\
		& BurnSr & DEN & SN7 & \\
		\hline
		
		DOFA
		& 80.6 (12)
		& 39.3 (3)
		& 61.8 (4)
		& 6.3 \\
		
		Scale-MAE
		& 76.7 (16)
		& 35.1 (12)
		& \textbf{63.0 (1)}
		& 9.7 \\
		
		TerraMindv1-B
		& 82.4 (6)
		& 37.9 (6)
		& 60.6 (7)
		& 6.3 \\
		
		TerraMindv1-L
		& 82.9 (4)
		& 37.9 (6)
		& 60.0 (9)
		& 6.3 \\
		
		SMARTIES-B
		& 82.8 (5)
		& 38.5 (4)
		& \underline{62.2 (2)}
		& 3.7 \\
		
		RAMEN
		& \textbf{85.0 (1)}
		& \underline{39.9 (2)}
		& 60.3 (8)
		& \underline{3.7} \\
		
		\hline
		\textbf{HeteroMix}
		& \underline{84.9 (2)}
		& \textbf{40.8 (1)}
		& 60.9 (5)
		& \textbf{2.7} \\
		\hline
	\end{tabular}
\end{table}

\begin{table}[t]
	\centering
	\small
	\setlength{\tabcolsep}{5pt}
	\renewcommand{\arraystretch}{1.12}
	\caption{\textbf{Modality adaptability across input configurations.} We report mIoU (\%) on CTM-SS and Sen1F11 using Sentinel-2 (S2), Sentinel-1 (S1), or both (S2+S1).}
	\label{tab:tab6}
	\begin{tabular}{l|cc|c}
		\hline
		Modalities
		& CTM-SS & Sen1F11 & Avg mIoU \\
		\hline
		
		S1
		& 46.4
		& 78.5
		& 62.5 \\
		
		S2
		& \underline{50.8}
		& \underline{90.7}
		& \underline{70.8} \\
		
		S2+S1
		& \textbf{57.3}
		& \textbf{91.1}
		& \textbf{74.2} \\
		
		\hline
	\end{tabular}
\end{table}

\begin{table}[t]
	\centering
	\small
	\setlength{\tabcolsep}{5pt}
	\renewcommand{\arraystretch}{1.12}
	\caption{\textbf{Spectral adaptability on HLS BurnScars.} mIoU (\%) with different numbers of spectral channels, using the same frozen pretrained tokenizer and encoder.}
	\label{tab:tab7}
	\begin{tabular}{lccc}
		\hline
		Bands & mIoU \\
		\hline
		
		RGB
		& 74.6 \\
		
		RGB + NIR Narrow
		& 76.9 \\
		
		RGB + NIR Narrow + SWIR1
		& 79.6 \\
		
		\textbf{RGB + NIR Narrow + SWIR1 + SWIR2}
		& \textbf{84.9}\\
		
		\hline
		\end{tabular}
	\end{table}

\begin{table}[t]
	\centering
	\small
	\setlength{\tabcolsep}{5pt}
	\renewcommand{\arraystretch}{1.12}
	\caption{\textbf{Spatial adaptability across token resolutions.} Comparison of mIoU (\%) on PASTIS and DynamicEarthNet. $GSD_{\mathrm{t}}$ denotes the ground spacing of the encoded token grid in meters.}
	\label{tab:tab8}
		\begin{tabular}{l c c c c c}
			\hline
			Dataset
			& Img size
			& Model
			& Input size
			& $GSD_{t}$
			& mIoU\\
			\hline
			
			\multirow{6}{*}{PASTIS}
			& \multirow{6}{*}{128}
			& \multirow{3}{*}{RAMEN}
			& \multirow{2}{*}{128}
			& 80
			& 33.3\\
			
			& & & & 40
			& 38.0\\
			
			& & & 64 & 20
			& 42.3\\
			
			\cline{3-6}
			
			&
			& \multirow{3}{*}{HeteroMix}
			& \multirow{2}{*}{128}
			& 80
			& 40.1\\
			
			& & & & 40
			& \underline{43.9}\\
			
			& & & 64 & 20
			& \textbf{46.5}\\
			
			\hline
			
			\multirow{6}{*}{DEN}
			& \multirow{6}{*}{1024}
			& \multirow{3}{*}{RAMEN}
			& 512
			& 48
			& 35.8\\
			
			& & & \multirow{2}{*}{256} & 24
			& 36.5\\
			
			& & & & 12
			& \underline{39.9}\\
			
			\cline{3-6}
			
			&
			& \multirow{3}{*}{HeteroMix}
			& 512
			& 48
			& 36.2\\
			
			& & & \multirow{2}{*}{256} & 24
			& 38.8\\
			
			& & & & 12
			& \textbf{40.8}\\
			
			\hline
			
		\end{tabular}
\end{table}

\begin{table}[t]
	\centering
	\small
	\setlength{\tabcolsep}{5pt}
	\renewcommand{\arraystretch}{1.12}
	\caption{\textbf{Temporal adaptability across downstream tasks.} mIoU (\%) on tasks using single-date and multi-temporal inputs.}
	\label{tab:tab9}
	\begin{tabular}{l|c|cc}
		\hline
		\multirow{2}{*}{Model}
		& \multicolumn{1}{c|}{\textbf{single-date}}
		& \multicolumn{2}{c}{\textbf{multi-temporal}} \\
		& Sen1F11 & PASTIS & DEN \\
		\hline
		
		Prithvi 1.0 100M
		& 90.4
		& 33.9
		& 27.9 \\
		
		SatlasNet
		& 90.3
		& 17.5
		& 36.3 \\
		
		RAMEN
		& \underline{91.0}
		& \underline{42.3}
		& \underline{39.9} \\
		
		\hline
		\textbf{HeteroMix}
		& \textbf{91.1}
		& \textbf{46.5}
		& \textbf{40.8} \\
		\hline
	\end{tabular}
\end{table}

\subsection{Generalization to Unseen Sensors and Products}

Tab.~\ref{tab:tab5} reports transfer performance on DynamicEarthNet, SpaceNet~7, and HLS BurnScars, covering sensors and products absent from pretraining. DynamicEarthNet contains four-band PlanetFusion imagery at 3\,m GSD, while SpaceNet~7 uses Planet RGB imagery at approximately 4\,m GSD. Both evaluate transfer to unseen Planet inputs. HLS BurnScars complements these sensor-level evaluations with product-level transfer, using six-band harmonized Landsat and Sentinel-2 imagery at 30\,m GSD.

With the pretrained encoder frozen, HeteroMix achieves 40.8\%, 60.9\%, and 84.9\% mIoU on DynamicEarthNet, SpaceNet~7, and HLS BurnScars. Across all three tasks, the pretrained tokenizer and encoder are reused without adding sensor-specific encoder parameters. Channel descriptors condition the projection kernels and expert routing, while kernel resizing accommodates different token patch sizes. Only the downstream prediction modules are trained. These results demonstrate the applicability of the learned representations to unseen sensors and products with different spectral configurations, spatial resolutions, and processing characteristics.

\subsection{Modality Adaptability}

HeteroMix accommodates single-modal and multimodal inputs
within a shared encoding architecture. Observations from
the selected modalities are mapped into a common token
space, concatenated, and jointly processed by the same
encoder. Random modality sampling during pretraining
exposes the model to different input combinations. We evaluate HeteroMix on CTM-SS and Sen1Floods11 using S1, S2, and S2+S1. As shown in Tab.~\ref{tab:tab6}, S2
outperforms S1 on both datasets, while combining the two
modalities yields the highest mIoU. On CTM-SS, multimodal
inputs achieve 57.3\% mIoU, improving over S2 alone by
6.5 percentage points. On Sen1Floods11, multimodal inputs achieve 91.1\% mIoU, improving over S2 alone by 0.4 percentage points.
These results demonstrate that HeteroMix
can accommodate both single-modal and multimodal inputs
without modality-specific encoding branches.

\subsection{Spectral Adaptability}
We evaluate HeteroMix on HLS BurnScars using progressively
expanded spectral inputs, from RGB to the full six-band
configuration. All settings reuse the same frozen pretrained
tokenizer and encoder, with only downstream prediction
modules trained. As shown in Tab.~\ref{tab:tab7}, mIoU increases
consistently as additional infrared bands are incorporated.
Starting from 74.6\% with RGB, adding narrow NIR improves
mIoU to 76.9\%, followed by 79.6\% with SWIR1. Including
SWIR2 yields the largest incremental gain of 5.3 percentage
points, reaching 84.9\% with all six bands. The full
configuration improves over RGB by 10.3 percentage points,
highlighting the value of additional infrared information
for burn-scar segmentation. These results demonstrate that
HeteroMix accommodates varying spectral configurations
within a shared architecture and effectively exploits
richer spectral inputs.

\subsection{Spatial Adaptability}

HeteroMix adjusts the spatial granularity of its
representations through configurable patch sizes.
For an input with ground sampling distance $g$,
a patch size of $p$ yields a token grid with ground
spacing $pg$. Resizable projection kernels accommodate
the specified patch size while preserving the native
resolution of the input imagery and reusing the same
pretrained tokenizer and encoder.

Tab.~\ref{tab:tab8} compares HeteroMix
with RAMEN at matched target token spacings and input
sizes on PASTIS and DynamicEarthNet.
HeteroMix outperforms RAMEN across all evaluated
configurations, with gains of 4.2--6.8 percentage points
on PASTIS and 0.4--2.3 points on DynamicEarthNet.
Across the tested configurations, finer token grids
are associated with higher segmentation accuracy:
HeteroMix reaches 46.5\% mIoU at 20\,m token spacing
on PASTIS and 40.8\% at 12\,m on DynamicEarthNet.
These results demonstrate the applicability of the
shared pretrained backbone across different spatial
tokenization settings.

\subsection{Temporal Adaptability}

We assess temporal adaptability on tasks using single-date
and multi-temporal inputs, comparing HeteroMix with
Prithvi, SatlasNet, and RAMEN.
As shown in Tab.~\ref{tab:tab9},
HeteroMix achieves the highest mIoU among the compared
models on all three tasks.
For single-date inputs, it reaches 91.1\% on Sen1F11.
For multi-temporal inputs, it achieves 46.5\% on PASTIS
and 40.8\% on DynamicEarthNet, exceeding RAMEN by
4.2 and 1.0 percentage points, respectively. These results support the applicability of a shared
pretrained backbone to both single-date observations
and image time series.

\end{document}